\documentclass[letterpaper]{article} 
\usepackage{aaai2027}  
\usepackage[hyphens]{url}  
\usepackage{graphicx} 
\usepackage{natbib}  
\usepackage{caption} 
\usepackage{amsmath}
\usepackage{amssymb}
\usepackage{booktabs}
\usepackage{multirow}
\usepackage{tabularx}
\usepackage{makecell}
\usepackage{array}

\graphicspath{{Figures/}}

\title{GuideStar: Architecture-Native Spatial Guidance for Space-Time Autoregression Video Generation}
\author{
    Shanhui Mo\textsuperscript{\rm 1},
    Yuanpeng Chen\textsuperscript{\rm 1},
    Jingyi Tang\textsuperscript{\rm 2},
    Yue Ma\textsuperscript{\rm 3}\corresponding
}

\affiliations{
    \textsuperscript{\rm 1}Independent Researcher\\
    \textsuperscript{\rm 2}Shandong University, Jinan, China\\
    \textsuperscript{\rm 3}The Hong Kong University of Science and Technology, Hong Kong, China
}

\makeatletter
\let\@oldmaketitle\@maketitle
\renewcommand{\@maketitle}{\@oldmaketitle
  \centering
    \includegraphics[width=0.9\textwidth]{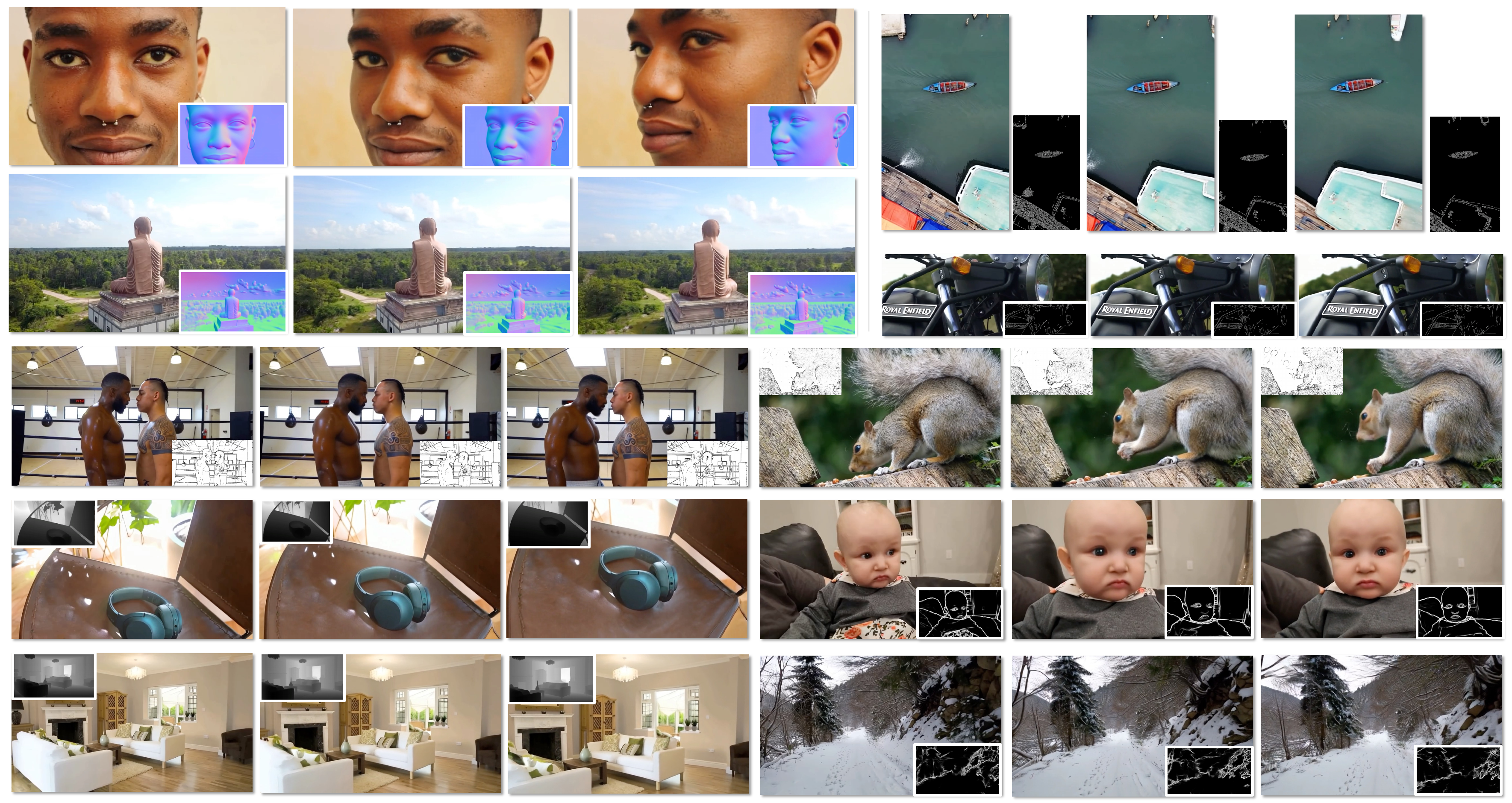}
    \captionof{figure}{Qualitative results of GuideStar. GuideStar enables controllable autoregressive video generation under diverse spatial conditions, including depth, normals, and edges. Insets show the input controls. By injecting spatial conditions at appropriate times, locations, and scales, GuideStar produces videos that faithfully follow the input structural guidance while maintaining high visual quality and temporal consistency.}
    \label{fig:teaser}
  \smallskip}
\makeatother

\begin{document}

\maketitle

\begin{abstract}
Spatiotemporal-pyramid autoregressive (AR) models have recently emerged
as a promising paradigm for video generation, yet fine-grained spatial
control remains largely underexplored. We find that directly adapting 2D
control mechanisms to this setting leads to two key challenges. First,
Scale-Frequency Conflict: injecting fine-grained controls at
early coarse stages disrupts global structure, whereas injecting them only
at later fine stages is too late to influence the established
spatiotemporal layout. Second, Control Granularity Mismatch: a
single full-resolution control representation cannot provide stage-matched
guidance throughout coarse-to-fine generation.
To address these challenges, we propose GuideStar, an
architecture-native spatial control framework for spatiotemporal-pyramid
AR video generation. From the representation perspective, GuideStar
constructs an Index-Aligned Control Pyramid that provides control
features matched to the temporal chunk and spatial scale of each visual
generation stage. From the injection perspective, Schedule-Consistent Residual Injection
integrates these features through zero-initialized token-wise residuals,
avoiding an additional time-scale mask while allowing the injected guidance
to propagate under the backbone's native AR visibility. We
further introduce lightweight Task Bias to distinguish diverse
spatial conditions within a shared control pathway, enabling unified
control over depth, surface normals, Canny, sketch, and HED in a single
model. Extensive experiments demonstrate that GuideStar consistently
improves spatial control accuracy over architecture-matched AR baselines
while maintaining competitive visual quality and temporal consistency.
\end{abstract}



\section{Introduction}
Video generation is rapidly evolving from diffusion-based models toward visual autoregressive (VAR) models. By autoregressively generating token sequences, VAR naturally aligns with token-based large language models (LLMs) and avoids costly iterative denoising. For instance, InfinityStar~\cite{infinitystar2025} reports inference speeds nearly an order of magnitude faster than mainstream diffusion models. This favorable efficiency-quality trade-off makes visual autoregressive models a promising foundation for future unified video generation frameworks.

Despite these advances, fine-grained spatial control in visual autoregressive generation remains underexplored. Visual AR models typically represent videos as continuous or discrete token sequences and predict them with Transformers following a model-specific autoregressive order. Early methods~\cite{zhou2025autoregressive} commonly adopt raster-scan ordering for token-by-token prediction, whereas recent works~\cite{var2024,infinitystar2025,videoar2026} introduce next-scale prediction, advancing in time while progressively refining spatial representations from coarse to fine. This predefined time-scale schedule raises a critical question: \textit{\textbf{when, where, and at what scale should spatial control features be injected to align with the model's native time-scale schedule?}}

\begin{figure*}[t]
\centering
\includegraphics[width=0.9\textwidth]{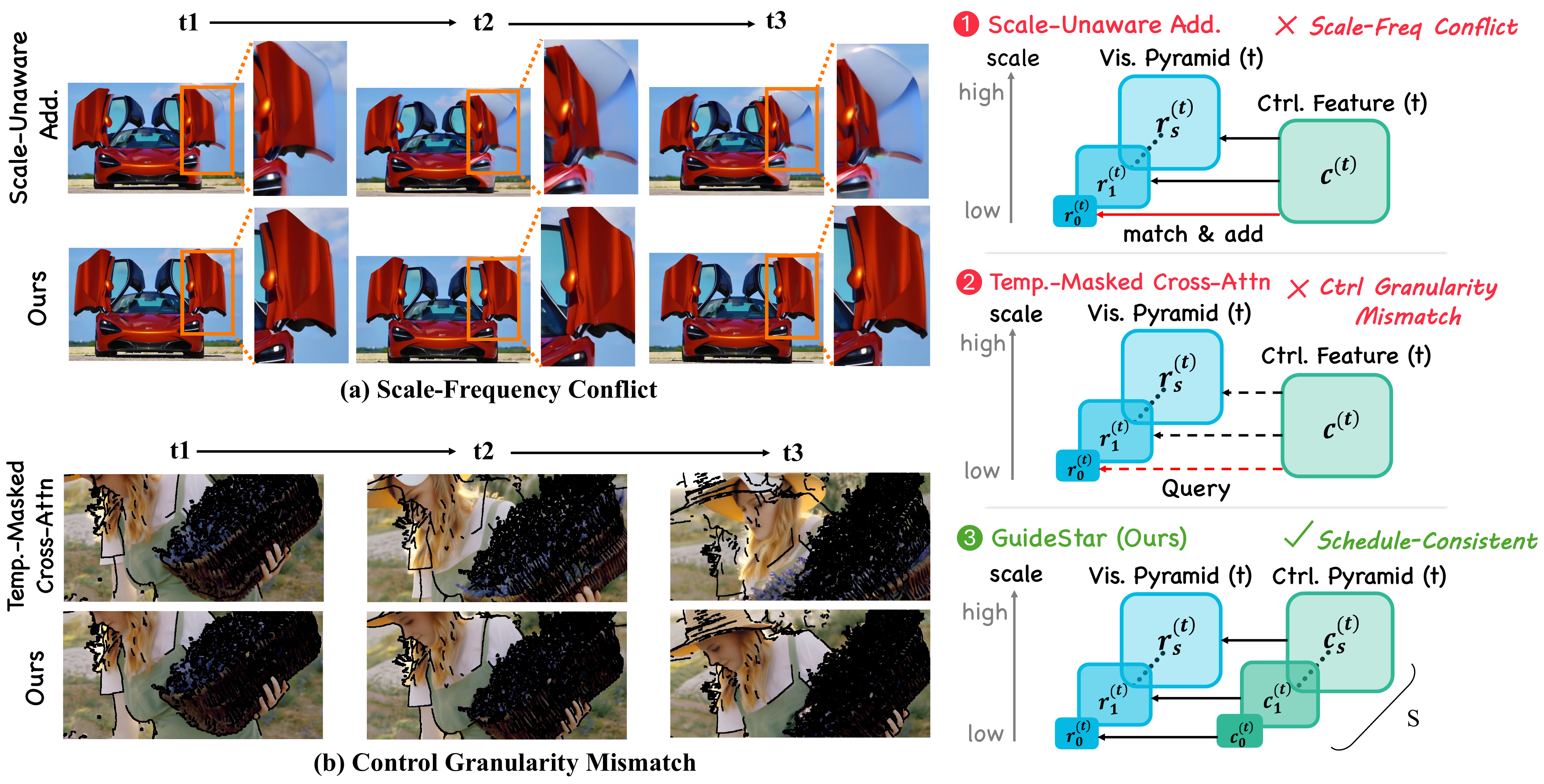}
\caption{Motivation and pilot observations.
(a) Scale-unaware addition injects high-frequency spatial controls into early coarse stages, causing the Scale-Frequency Conflict.
(b) Temporally masked cross-attention queries a full-resolution control representation, but fails to extract stage-matched guidance, leading to Control Granularity Mismatch.
GuideStar addresses these issues by constructing an
Index-Aligned Control Pyramid and injecting its features through Schedule-Consistent Residual Injection, propagating guidance under the backbone's native AR visibility. Quantitative comparisons are provided in Table~\ref{tab:main_and_ablation}.}
\label{fig:motivation}
\end{figure*}

A naive baseline is to transfer condition-injection mechanisms from controllable 2D image generation~\cite{controlar2024,wang2024ominicontrol}, encoding edges, normals, and depth into a single fine-grained control representation. However, spatiotemporal-pyramid AR models~\cite{infinitystar2025} generate stage by stage following a specific time-scale order, rather than synthesizing videos in a single pass. Since this single-scale control representation lacks stage-matched coarse features, injecting it at early coarse stages can introduce excessive high-frequency details and disrupt global layout formation, causing the \textbf{Scale-Frequency Conflict} (Fig.~\ref{fig:motivation}(a)). Conversely, injecting it only at later fine scales is insufficient, since primary spatiotemporal structures have been determined in earlier AR stages.

Another plausible baseline is to adopt the cross-attention mechanism commonly used to integrate external visual features in multimodal large language models and controllable generation~\cite{meta2024llama32vision,wang2026liveedit, ma2026livelight, ma2024followpose, ma2025followyourmotion, hu2026physeditworld, li2026fight, huang2026av, bohle2025casa,duan2025unic}. In our pilot study, we implement a temporally masked cross-attention branch, where the currently generated visual tokens directly query full-resolution control features, expecting the model to learn which control cues to select at different generation stages. However, we find that this design struggles to inject spatial control effectively. This is because a single full-resolution control representation does not explicitly provide stage-matched control granularities, making it difficult for the model to extract appropriate guidance during coarse-to-fine generation. We refer to this issue as \textbf{Control Granularity Mismatch}.
  
To address these challenges, we propose \textbf{GuideStar}, short for Guided Space-Time Autoregression. We formulate spatial conditioning from two complementary aspects: control representation and control injection.

First, from the representation perspective, GuideStar constructs an
\textbf{Index-Aligned Control Pyramid}, transforming spatial conditions
into a control pyramid aligned stage by stage with the backbone's visual
pyramid across temporal chunks and spatial scales. This explicit
pyramid-to-pyramid correspondence allows each generation stage to receive
control guidance at the appropriate granularity, thereby mitigating the
Scale-Frequency Conflict and Control Granularity Mismatch.

Second, from the injection perspective, GuideStar introduces
\textbf{Schedule-Consistent Residual Injection}. Although the control
pyramid is aligned with the visual pyramid across time and scale, injecting
these pyramid features through cross-attention would require an additional
time-scale mask to match the backbone's autoregressive visibility. Instead,
we flatten the control pyramid in the same order as the visual tokens and
inject it through zero-initialized token-wise residuals, allowing the
guidance to propagate under the native AR mask while preserving the
backbone's time-scale schedule.

Finally, to unify diverse spatial signals such as edges, depth maps, and surface normals within a single model, we introduce a shared control encoder with lightweight \textbf{Task Bias} to distinguish different condition types.

In summary, our main contributions are as follows:
\begin{enumerate}
    \item We introduce GuideStar, an architecture-native spatial control framework for spatiotemporal-pyramid autoregressive video generation.
    \item We identify two key challenges: the Scale-Frequency Conflict and Control Granularity Mismatch. We address them from complementary representation and injection perspectives through an Index-Aligned Control Pyramid and Schedule-Consistent Residual Injection.
    \item We introduce lightweight Task Bias to unify diverse spatial conditions, including Canny edges, depth maps, and surface normals, within a single model. Experiments demonstrate accurate spatial control and strong temporal consistency with minimal parameter overhead.
\end{enumerate}


\begin{figure*}[t]
\centering
\includegraphics[width=0.9\textwidth]{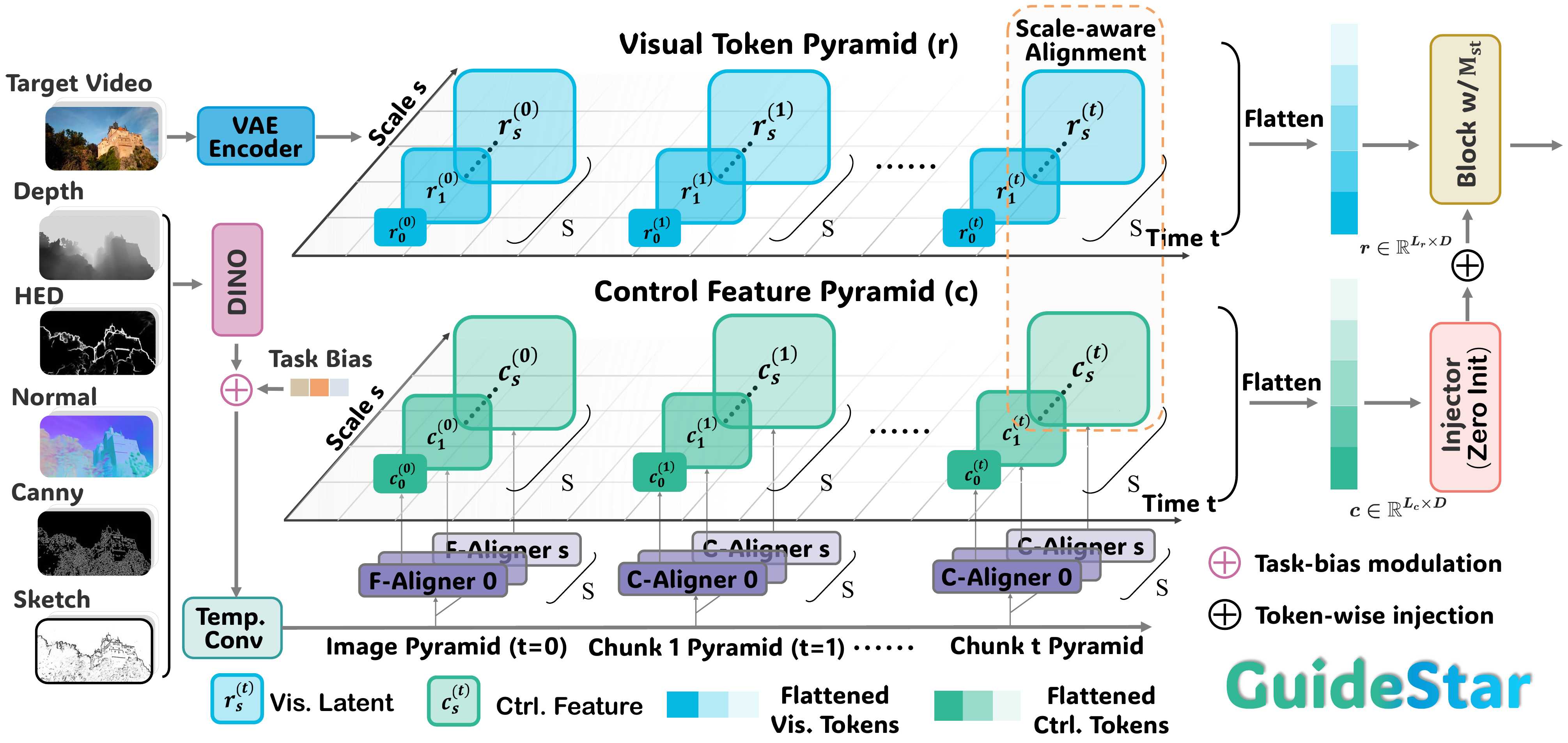}
\caption{Overview of GuideStar.
(1) Control Representation: Index-Aligned Control Pyramid. Spatiotemporal aligners build a control feature pyramid $c_s^{(t)}$ matched to the visual-token pyramid $r_s^{(t)}$ at each spatial scale $s$ and temporal chunk $t$.
(2) Control Injection: Schedule-Consistent Residual Injection. Control and visual tokens follow the same spatiotemporal order and are injected through zero-initialized residual injectors, with subsequent propagation constrained by the native AR mask $M_{st}$.
(3) Task-Biased Condition Unification. A shared control encoder handles diverse spatial conditions, while lightweight Task Biases distinguish depth, normals, edges, and sketches for unified control within a single model.}
\label{fig:guidestar_overview}
\end{figure*}

\section{Related Work}

\subsection{Visual Autoregressive Modeling}

Visual autoregressive (AR) models have gained increasing attention in image
and video generation due to their compatibility with large language models
and strong scalability~\cite{var2024,sun2024autoregressive,zhou2025autoregressive}.
Unlike early raster-scan methods with limited global-structure modeling,
Visual Autoregressive modeling~\cite{var2024} reformulates image generation
as hierarchical next-scale prediction, progressively generating visual
representations from coarse layouts to fine details.

Subsequent works advance visual AR modeling through improved
representations, efficient generation, multimodal unification, and
scale-wise modeling~\cite{infinity2024,chang2024autoregressive,
nextstep1_2025,continuousvar2025,yuan2025bridging,guo2025fastvar,
zhuang2025vargpt,zhuang2025vargptv1,xie2026unleashing,
huang2025nfig,Zhang_2026_CVPR,lian2026moss}.
This coarse-to-fine paradigm has also been extended to video generation:
VideoAR~\cite{videoar2026} combines intra-frame next-scale prediction with
causal next-frame generation, while InfinityStar~\cite{infinitystar2025}
models videos as discrete spacetime pyramids to jointly capture spatial
refinement and temporal dynamics. 

Overall, by generating visual content autoregressively from coarse layouts to fine details, the next-scale AR paradigm provides an efficient and scalable foundation for image and video generation.

\subsection{Controllable Autoregressive Generation}
Controllable visual generation aims to guide synthesis with user-specified conditions~\cite{cvgsurvey2025,qiu2024tfb, qiu2025duet, qiu2025DBLoss, hu2023unicontrolnet,zhao2023unicontrol,dualprocess2025}. In autoregressive image generation, existing methods typically incorporate conditions either by formulating conditional synthesis as unified token prediction~\cite{editar2025,wang2025omnigenar}, or by encoding spatial inputs into control tokens compatible with the AR backbone~\cite{controlar2024}. With the emergence of VAR, the key challenge of controllable generation shifts from simply injecting conditions to aligning condition injection with the scale-wise generation process.

Recent works therefore explore scale-aware control for image-level VAR models. ControlVAR~\cite{controlvar2024} jointly models images and pixel-level conditions under next-scale prediction, while SCALAR~\cite{scalar2025} performs scale-wise conditional decoding. ScaleWeaver~\cite{scaleweaver2025} incorporates reference information through multi-scale attention, and VAR-CLIP~\cite{varclip2024} connects CLIP semantics with VAR-based image generation. 

Despite these advances, current methods remain largely confined to 2D images, leaving spatial condition injection for next-scale autoregressive video generation underexplored. Since spatiotemporal-pyramid AR models follow a predefined time-scale order, effective control requires spatial conditions to be injected at the right time, position, and scale.

\section{Method}

\subsection{Preliminaries}

Autoregressive video generation models, exemplified by InfinityStar~\cite{infinitystar2025}, represent videos as discrete space-time pyramids, advancing over temporal chunks while progressively refining spatial representations from coarse layouts to fine details.

Formally, a video is partitioned into temporal chunks:
\begin{equation}
\mathcal{V}=\{v_0,v_1,\ldots,v_T\},
\quad t\in\{0,1,\ldots,T\},
\label{eq:video_chunks}
\end{equation}

where $v_0$ provides the initial visual context, and subsequent chunks
$\{v_t\}_{t=1}^{T}$ model the temporal dynamics.

Within each chunk $t$, the model constructs residual visual tokens over
a hierarchy of spatial scales:
\begin{equation}
r_s^{(t)}\in\mathbb{R}^{F_t\times h_s\times w_s\times D},
\quad s\in\{0,1,\ldots,S\}.
\label{eq:visual_tokens}
\end{equation}
Here, $F_t$ is the number of frames in chunk $t$, $(h_s,w_s)$ denotes the
token resolution at scale $s$, and $D$ is the hidden dimension. 

Let $\mathcal{R}=\{r_s^{(t)}\}_{t=0,s=0}^{T,S}$ denote the complete
visual token pyramid. Given a text prompt $\psi$, generation is
factorized along the backbone's native time-scale schedule:
\begin{equation}
p(\mathcal{R}\mid\psi)
=
\prod_{t=0}^{T}\prod_{s=0}^{S}
p\!\left(
r_s^{(t)}
\,\middle|\,
\mathcal{H}_s^{(t)},\tilde r_s^{(t)},\psi
\right).
\label{eq:ar_factorization}
\end{equation}
Here, $\mathcal{H}_s^{(t)}$ is the causal context visible under the
spatiotemporal mask $M_{st}$, and $\tilde r_s^{(t)}$ is the
scale-transition prior upsampled from $r_{s-1}^{(t)}$ for $s>0$.

Notably, the sparse spatiotemporal mask $\mathbf{M}_{st}$ defines the
backbone's native time-scale visibility constraints. Accordingly, we
formulate spatial conditioning from two complementary aspects:
\textbf{control representation} via an index-aligned control pyramid
(Sec.~3.2) and \textbf{control injection} via schedule-consistent residual
injection (Sec.~3.3).

\subsection{Index-Aligned Control Pyramid}

From the \textbf{control representation} perspective, each generation
stage requires guidance matched to its temporal chunk and spatial scale.
As shown in Fig.~\ref{fig:motivation}(a), injecting fine-grained controls
at early coarse stages disrupts global layout formation, whereas delaying
them to later fine stages is too late to revise the established
spatiotemporal structure, leading to the \textbf{Scale-Frequency Conflict}.
Moreover, querying the same full-resolution control representation at every
stage makes it difficult to learn which control cues to select, leading to
\textbf{Control Granularity Mismatch}
(Fig.~\ref{fig:motivation}(b)). GuideStar constructs an
\textbf{Index-Aligned Control Pyramid} aligned stage by stage with the
backbone's space-time visual pyramid.

Specifically, given a spatial control signal $\mathbf{x}$ (e.g., Canny edge map), we
first extract a general-purpose structural prior using a pretrained visual
encoder $\mathbf{\Phi}_{\mathrm{DINO}}$:
\begin{equation}
\mathbf{Z}=\mathbf{\Phi}_{\mathrm{DINO}}(\mathbf{x}).
\label{eq:dino_feature}
\end{equation}

To construct the space-time control pyramid, we align the control features
along the temporal and spatial dimensions in two successive steps. First, a 1D temporal compressor
$\mathbf{\Gamma}_{\mathrm{time}}$ maps $\mathbf{Z}$ into chunk-level
features:

\begin{equation}
\hat{\mathbf{Z}}
=
\mathbf{\Gamma}_{\mathrm{time}}(\mathbf{Z})
=
\{\hat{\mathbf{Z}}_t\}_{t=0}^{T}.
\label{eq:temporal_compression}
\end{equation}

Given the temporally aligned features, each slice
$\hat{\mathbf{Z}}_t$ is further aligned to spatial scale $s$ by a
scale-dependent downsampling operator $\mathcal{D}_s(\cdot)$. We then apply two sets of scale-specific aligners, implemented as lightweight projection layers, to produce the tokens $\mathbf{c}_s^{(t)}$ of the space-time control pyramid.
Specifically, $\mathcal{A}_s^{\mathrm{F}}$ is used for the initial chunk,
while $\mathcal{A}_s^{\mathrm{C}}$ is used for subsequent temporal chunks:

\begin{equation}
\mathbf{c}_s^{(t)}
=
\begin{cases}
\mathcal{A}_s^{\mathrm{F}}\!\left(
\mathcal{D}_s(\hat{\mathbf{Z}}_0)
\right), & t=0,\\[2pt]
\mathcal{A}_s^{\mathrm{C}}\!\left(
\mathcal{D}_s(\hat{\mathbf{Z}}_t)
\right), & t>0,
\end{cases}
\quad
\mathbf{c}_s^{(t)}
\in
\mathbb{R}^{F_t\times h_s\times w_s\times D}.
\label{eq:scale_alignment}
\end{equation}
where
$\mathbf{c}_s^{(t)}$ denotes the stage-aligned control feature for temporal chunk t and spatial scale s.

This process yields the complete control feature pyramid:
\begin{equation}
\mathcal{P}_c
=
\left\{
\mathbf{c}_s^{(t)}
\right\}_{t=0:T,\,s=0:S}.
\label{eq:control_pyramid}
\end{equation}

Overall, the Index-Aligned Control Pyramid $\mathcal{P}_c$ transforms a spatial condition into stage-specific control features $\mathbf{c}_s^{(t)}$ aligned with each visual representation $\mathbf{r}_s^{(t)}$. This explicit stage-wise correspondence allows each AR stage to receive structural guidance at the appropriate temporal chunk and spatial scale, providing the representation basis for schedule-consistent injection.

\subsection{Schedule-Consistent Residual Injection}

Having obtained the control pyramid across temporal chunks and spatial
scales, we next address the \textbf{control injection} perspective: how
to integrate it while preserving the backbone's native time-scale
visibility constraints. 

A plausible baseline is to inject the
control pyramid through cross-attention, as commonly done for external
visual features in multimodal large language models and controllable
generation~\cite{bohle2025casa,duan2025unic}.
However, a separate attention branch requires an additional
time-scale visibility mask. Consider a visual token $\mathbf{r}_s^{(t)}$ generated at
stage $(t,s)$. A temporal mask prevents it from accessing control tokens
in future chunks, i.e., $\mathbf{c}_{s'}^{(\tau)}$ with $\tau>t$, but
does not restrict its access to finer-scale control tokens
$\mathbf{c}_{s'}^{(t)}$ with $s'>s$ in the same chunk. Consequently, a coarse-scale visual token may prematurely access control
tokens from future finer-scale stages. This violates the backbone's
native coarse-to-fine visibility constraints. 

Instead of using cross-attention, which requires an additional time-scale
visibility mask, GuideStar injects the space-time control pyramid through
an architecture-native strategy: \textbf{Schedule-Consistent Residual
Injection}.

Specifically, we first flatten the control pyramid into a one-dimensional sequence aligned with the visual tokens:

\begin{equation}
\mathbf{c}
=
\mathrm{Flatten}(\mathcal{P}_c)
\in\mathbb{R}^{L\times D},
\quad
L=\sum_{t=0}^{T}\sum_{s=0}^{S}F_t h_s w_s .
\label{eq:flatten_control}
\end{equation}
This flattening operation establishes a one-to-one correspondence between the visual and control tokens across every temporal chunk, spatial scale, and spatial position.

Let $\mathbf{h}_{\ell}\in\mathbb{R}^{L\times D}$ denote the hidden states of the visual tokens prior to the $\ell$-th Transformer block. We inject the control features via a token-wise MLP:

\begin{equation} \begin{aligned} \widetilde{\mathbf{h}}_{\ell,i} &= \mathbf{h}_{\ell,i} + \mathrm{Injector}_{\ell}(\mathbf{c}_{i}), \quad i=1,\ldots,L,\\ \mathbf{h}_{\ell+1} &= \mathrm{Block}_{\ell} \!\left( \widetilde{\mathbf{h}}_{\ell}; M_{st},\psi \right). \end{aligned} \label{eq:causal_injection} \end{equation}

To preserve the backbone's pre-trained capabilities at the onset of training, the injector is initialized to zero.

Once added to the visual hidden states, the control residuals propagate
under the backbone's native spatiotemporal mask $M_{st}$, following the
same time-scale visibility constraints as the visual tokens.

\subsection{Task-Biased Condition Unification}
GuideStar further supports diverse spatial conditions, including depth maps, surface normals, and edges, within a single model. Rather than training separate adapters for different condition types, we use a shared DINO encoder to project them into a common structural feature space and distinguish each condition type with a lightweight learnable \textbf{Task Bias} ~\cite{ye2024unic}.

Let $\mathbf{x}^{(m)}$ denote the input of the
$m$-th condition type, where $m\in\{1,\ldots,M\}$. We assign each
condition type a learnable bias $\mathbf{e}_{\mathrm{task}}^{(m)}$ and
compute:

\begin{equation}
\mathbf{Z}^{(m)}
=
\mathbf{\Phi}_{\mathrm{DINO}}\!\left(\mathbf{x}^{(m)}\right)
+
\mathbf{e}_{\mathrm{task}}^{(m)},
\label{eq:task_bias}
\end{equation}

where $\mathbf{e}_{\mathrm{task}}^{(m)}$ is a condition-specific channel bias broadcast along temporal and spatial dimensions of the feature map.

The resulting feature $\mathbf{Z}^{(m)}$ is used to construct an index-aligned spatiotemporal control pyramid:
\begin{equation}
\begin{aligned}
\mathcal{P}_c^{(m)}
=
\mathcal{G}\!\Big(
\mathbf{Z}^{(m)};
\mathbf{\Gamma}_{\mathrm{time}},
\{\mathcal{A}_s^{\mathrm{F}},
\mathcal{A}_s^{\mathrm{C}}\}_{s=0}^{S}
\Big),
\end{aligned}
\label{eq:shared_pipeline}
\end{equation}

where $\mathcal{G}(\cdot)$ denotes the pyramid construction process
introduced in Sec.~3.2. The resulting control pyramid $\mathcal{P}_c^{(m)}$ is then integrated
into the backbone through the shared Schedule-Consistent Residual
Injection mechanism described in Sec.~3.3.

The entire control pipeline, including the DINO encoder, temporal compressor, scale-aware aligners, and layer-wise injectors, is shared across condition types. Only the lightweight Task Bias $\mathbf{e}_{\mathrm{task}}^{(m)}$ are condition-specific, serving as compact indicators for different spatial controls. This design enables multi-condition spatial control within a single model, reducing parameter overhead while preserving schedule-consistent injection.

\begin{figure*}[t]
  \centering
  \includegraphics[width=0.95\textwidth]{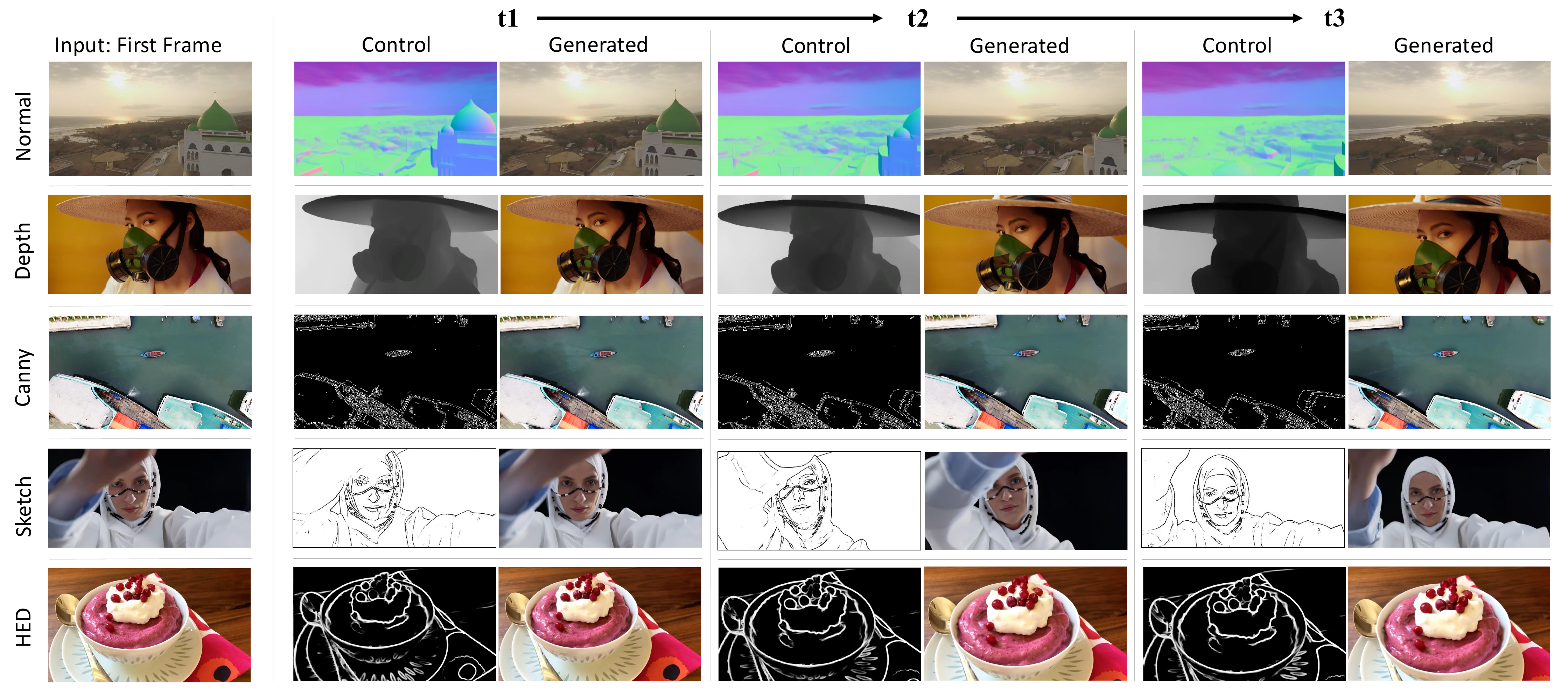}
  \caption{
    Frame-wise spatial control over time.
    For each condition, we show the input first frame and the
    control/generated pairs at $t_1$, $t_2$, and $t_3$. GuideStar follows
    time-varying spatial controls across surface normals, depth, Canny,
    sketch, and HED, while maintaining coherent appearance across frames.}
  \label{fig:qual_temporal}
\end{figure*}

\begin{table*}[!t]
\centering
\small
\setlength{\tabcolsep}{4.5pt} 
\begin{tabular}{cllccccc}
\toprule
\multirow{2}{*}{\textbf{Category}}
& \multirow{2}{*}{\textbf{Method / Variant}}
& \multirow{2}{*}{\textbf{Setting}}
& \multicolumn{1}{c}{Visual Quality}
& \multicolumn{2}{c}{Reference Fidelity}
& \multicolumn{1}{c}{Temporal}
& \multicolumn{1}{c}{Ctrl. Acc.} \\
\cmidrule(lr){4-4}
\cmidrule(lr){5-6}
\cmidrule(lr){7-7}
\cmidrule(lr){8-8}
&
&
& MUSIQ$\uparrow$
& LPIPS$\downarrow$
& CLIP-I$\uparrow$
& TCE $\downarrow$
& Canny F1@3px$\uparrow$ \\
\midrule
\multirow{2}{*}{\textbf{Baselines}} 
& InfinityStar (Base AR)
& No Control
& 63.0154
& 0.4900
& 0.9353
& 0.0484
& N/A \\
& Ctrl-Adapter
& Canny
& 61.4747
& 0.2683
& 0.9537
& 0.0302
& 0.7817 \\
\midrule
\multirow{2}{*}{\makecell{\textbf{Control} \\ \textbf{Design}}} 
& Scale-Unaware Addition
& Canny
& 58.9116
& 0.3649
& 0.9561
& 0.0373
& 0.6219 \\
& Temporal-Masked Cross-Attn
& Canny
& \textbf{60.8481}
& 0.4698
& 0.9323
& 0.0474
& 0.4307\\
\cmidrule(lr){1-8} 
\multirow{3}{*}{\makecell{\textbf{Injection} \\ \textbf{Timing}}}
& Skip First 3 Stages
& Canny
& 59.5999
& 0.3835
& 0.9530
& 0.0371
& 0.5975 \\
& Skip First 6 Stages
& Canny
& 57.6644
& 0.4381
& 0.9404
& 0.0425
& 0.5227 \\
& Skip First 10 Stages
& Canny
& 60.5608
& 0.4578
& 0.9476
& 0.0460
& 0.4593 \\
\midrule
\multirow{2}{*}{\makecell{\textbf{GuideStar} \\ \textbf{(Ours)}}} 
& GuideStar-Single
& Canny
& 60.1725
& 0.3185
& 0.9615
& 0.0332
& 0.6832 \\
& GuideStar-Unified
& Canny
& 60.3624
& \textbf{0.2984}
& \textbf{0.9617}
& \textbf{0.0294}
& \textbf{0.7240} \\
\bottomrule
\end{tabular}
\normalsize
\caption{
Main comparison and ablations under Canny control.
The uncontrolled InfinityStar backbone serves as a quality reference
(Canny F1@3px is N/A). We compare an external diffusion-based baseline
(Ctrl-Adapter), architecture-matched AR variants, and GuideStar under
single-condition and unified-condition training.
Ablations examine control design and injection timing.
Bold denotes the best result among controlled AR methods.
}
\label{tab:main_and_ablation}
\end{table*}

\section{Experiment}

\subsection{Experimental Setup}
 GuideStar is trained on approximately 60K high-quality clips filtered from OpenVid-1M~\cite{openvid1m} and MiraData~\cite{miradata}, from which we construct five frame-aligned control conditions: Canny, HED, sketch, depth, and surface normals. The model is trained for 40K steps on 8 NVIDIA A100 GPUs, using DINOv3~\cite{simeoni2026dinov3} as the shared feature extractor. The pretrained AR backbone remains frozen, and only the control modules are optimized. We compare against the uncontrolled InfinityStar~\cite{infinitystar2025} backbone as a quality reference, Ctrl-Adapter~\cite{ctrladapter} as an external diffusion-based baseline, and architecture-matched AR variants including Scale-Unaware Addition, Temporal-Masked Cross-Attention, and delayed-injection variants skipping the first 3, 6, or 10 stages. The test set consists of 200 videos, each containing 81 frames at 16 fps. We report GuideStar under single-condition and unified-condition training. Evaluation covers visual quality using MUSIQ, reference fidelity using LPIPS and CLIP-I, temporal consistency using TCE, and spatial control accuracy using condition-specific F1, Pearson, and cosine metrics.

\begin{figure*}[t]
  \centering
  \includegraphics[width=\textwidth]{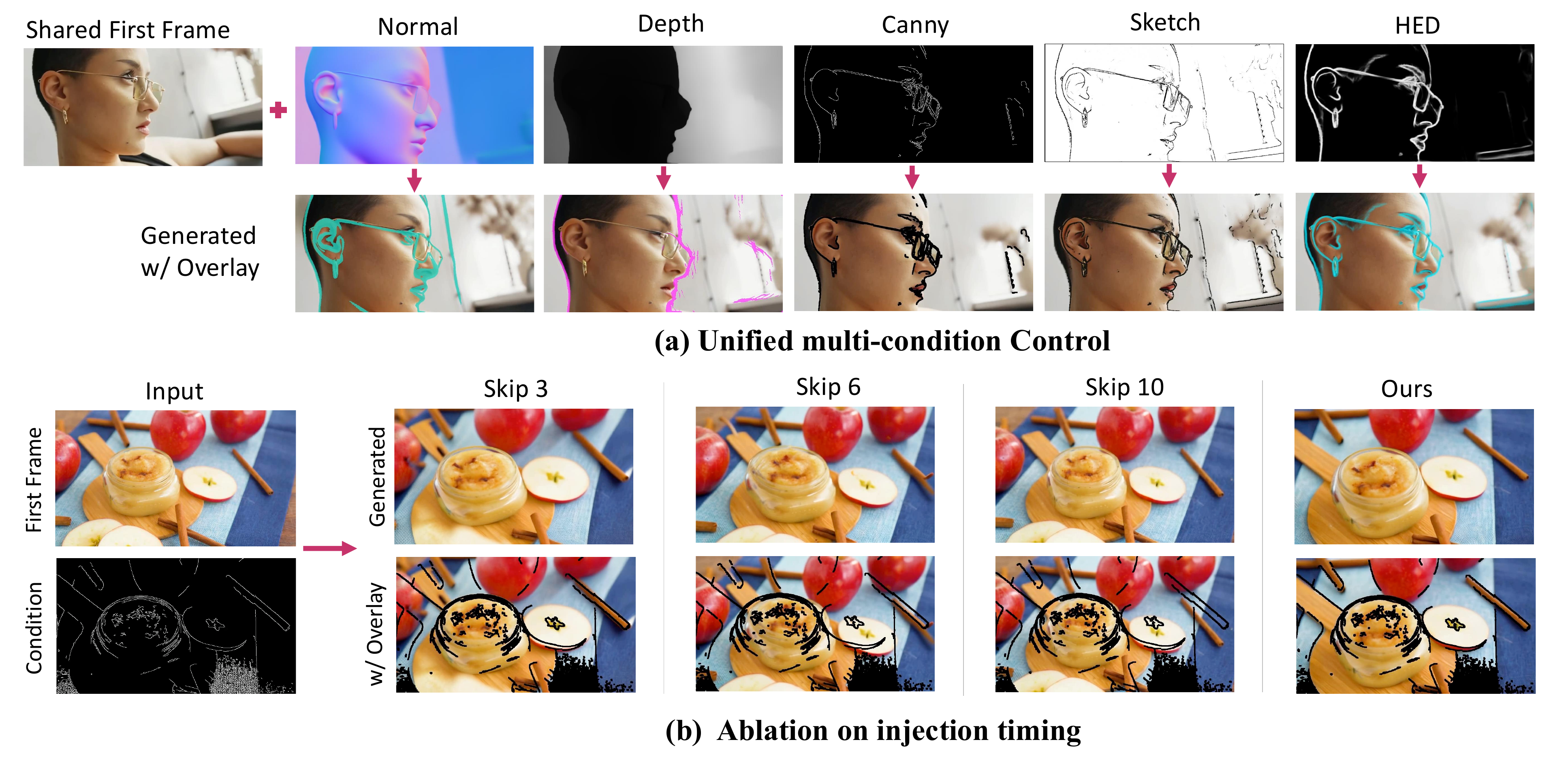}
    \caption{ Qualitative results and ablation on control injection. (a) Unified multi-condition control. Given a shared first frame, a single GuideStar model generates videos following diverse spatial control conditions, including surface normals, depth, Canny, sketch, and HED, achieving precise spatial alignment. (b) Ablation on injection timing. We compare GuideStar with variants that skip the first 3, 6, or 10 stages of the spatiotemporal pyramid. Delaying injection misses early layout formation and leads to severe structural misalignment.  }
  \label{fig:combined_results}
\end{figure*}

\subsection{Main Results}


\begin{table}[t]
\centering
\small
\setlength{\tabcolsep}{1mm}

\begin{tabular}{@{}lcccccc@{}}
\toprule
\textbf{Cond.}
& \multicolumn{2}{c}{\textbf{Acc.$\uparrow$}}
& \multicolumn{2}{c}{\textbf{LPIPS$\downarrow$}}
& \multicolumn{2}{c@{}}{\textbf{MUSIQ$\uparrow$}} \\
\cmidrule(lr){2-3}
\cmidrule(lr){4-5}
\cmidrule(lr){6-7}
& W/o & W/ & W/o & W/ & W/o & W/ \\
\midrule
Normal & 0.9699 & 0.9791 & 0.3198 & 0.2920 & 60.1551 & 60.6192 \\
Depth  & 0.9328 & 0.9482 & 0.3333 & 0.3041 & 60.0054 & 60.4231 \\
Canny  & 0.6619 & 0.7240 & 0.3259 & 0.2984 & 59.8617 & 60.3624 \\
Sketch & 0.6852 & 0.7747 & 0.3111 & 0.2811 & 60.2282 & 60.4215 \\
HED    & 0.5416 & 0.6435 & 0.3133 & 0.2854 & 59.9916 & 60.4374 \\
\bottomrule
\end{tabular}

\normalsize
\caption{Multi-condition evaluation and task bias ablation.
W/ and W/o denote with and without condition-specific task biases.
Control accuracy (Acc.) uses cosine similarity for normals,
Pearson correlation for depth, and F1 for Canny, sketch, and HED.}
\label{tab:task_bias_ablation}
\end{table}

\paragraph{Main comparison.}
Table~\ref{tab:main_and_ablation} compares GuideStar with an external diffusion-based baseline and architecture-matched AR variants under Canny control. Among controlled AR methods, GuideStar-Unified achieves the best control accuracy, reaching 0.7240 Canny F1@3px, compared with 0.6219 for Scale-Unaware Addition and 0.4307 for Temporal-Masked Cross-Attention. It also obtains the best LPIPS, CLIP-I, and TCE among controlled AR variants while maintaining competitive visual quality. These results show that aligning control guidance with the backbone's native generation schedule improves spatial controllability without sacrificing generation fidelity or temporal consistency.

\paragraph{Unified-condition control.}
Table~\ref{tab:task_bias_ablation} evaluates a single unified GuideStar model across five spatial conditions. The model effectively handles both dense geometric guidance and sparse structural constraints, achieving 0.9791 cosine similarity for normals, 0.9482 Pearson correlation for depth, and strong F1 scores across Canny, sketch, and HED. Visual quality also remains stable across conditions. Compared with GuideStar-Single, unified-condition training improves Canny F1@3px from 0.6832 to 0.7240, together with better LPIPS and TCE. These gains suggest that sharing the control pathway across related spatial conditions strengthens structural controllability while improving generation fidelity and temporal consistency.

\subsection{Ablation Studies}

\paragraph{Injection timing.}
We delay control injection by skipping the earliest 3, 6, or 10 stages of the spatiotemporal pyramid. As injection starts progressively later, Canny F1@3px decreases from 0.5975 to 0.5227 and 0.4593, respectively. Fig.~\ref{fig:combined_results}(b) further shows increasingly severe structural misalignment as more early pyramid stages are skipped. These results indicate that coarse stages already determine the primary spatiotemporal layout, including object placement and global structure, which later fine-scale stages have limited capacity to revise. Effective spatial control therefore requires guidance to participate early and progressively throughout the backbone's native coarse-to-fine trajectory.

\paragraph{Alternative control designs.}
To validate the failure modes in Fig.~2, we compare GuideStar with Scale-Unaware Addition and Temporal-Masked Cross-Attention. Scale-Unaware Addition reaches 0.6219 Canny F1@3px and reduces MUSIQ to 58.91, supporting the Scale-Frequency Conflict in Fig.~2(a): fine-grained control disrupts coarse-stage structure formation, degrading both controllability and visual quality.

Temporal-Masked Cross-Attention shows another failure mode. Despite a MUSIQ of 60.85, its Canny F1@3px drops to 0.4307, with the weakest LPIPS, CLIP-I, and TCE among controlled AR variants. As shown in Fig.~2(b), a single full-resolution control representation lacks stage-wise correspondence, making stage-matched guidance difficult to extract. GuideStar overcomes both failure modes, improving control
accuracy, fidelity, and temporal consistency.

\paragraph{Task bias.}
Adding lightweight task biases consistently improves control accuracy and LPIPS across all five control conditions while maintaining stable MUSIQ. The gains are particularly evident for sparse structural controls, where Canny, sketch, and HED F1 improve from 0.6619, 0.6852, and 0.5416 to 0.7240, 0.7747, and 0.6435, respectively. These results show that task biases distinguish control types within the shared pathway without sacrificing visual quality.

\section{Conclusion}
This work answers a central question in controllable
spatiotemporal-pyramid AR video generation: when, where,
and at what scale to inject spatial control?
GuideStar injects control at the corresponding AR stage,
spatial token position, and pyramid scale while preserving
the backbone's native time-scale visibility.
It achieves accurate, temporally consistent spatial control
with a frozen backbone and no extra attention branch.

\clearpage
\bibliography{aaai2027}

\end{document}